\documentclass{article}

\usepackage{PRIMEarxiv}

\usepackage[utf8]{inputenc} 
\usepackage[T1]{fontenc}    
\usepackage{hyperref}       
\usepackage{url}            
\usepackage{booktabs}       
\usepackage{amsfonts}       
\usepackage{nicefrac}       
\usepackage{microtype}      
\usepackage{lipsum}
\usepackage{fancyhdr}       
\usepackage{graphicx}       
\usepackage{xcolor}
\usepackage{amsmath}
\usepackage{natbib}
\graphicspath{{media/}}     

\title{Language Models Monitor but Avoid Epistemic Uncertainty Mediated by Instruction}

\author{
  Jianning Chen\\
  Neural Computation Unit\\
  Okinawa Institute of Science and Technology\\
  Okinawa, Japan\\
  \texttt{jianning.chen@oist.jp} \\
   \And
  Hiro Taiyo Hamada\\
  Persona Intelligence Lab \\
  ARAYA Inc.\\
  Tokyo, Japan\\
  \texttt{hamada\_h@araya.org} \\
}

\begin{document}

\maketitle

\begin{abstract}

Being curious and actively exploring for information is often a foundation of effective learning and adaptive decision-making. Animals and humans can seek information to resolve epistemic uncertainty arising from a lack of knowledge. However, large language models (LLMs) often exhibit unsatisfactory exploratory behavior for unclear reasons. To investigate the factors influencing and mechanisms underlying the lack of exploration, we instruct LLMs to perform a multi-armed bandit (MAB) task while manipulating the environment's stationarity, task difficulty, task framing, and LLM persona. LLMs closely monitor epistemic uncertainty but strongly avoid it, consistently across stationarity and difficulty. Decoupling the task from a reward-maximization frame and instructing an uncertainty-approaching persona mitigates the uncertainty avoidance. A steering experiment with decoding analysis provides causal evidence that mitigating uncertainty avoidance is driven by a decrease in the representation of the chosen arm's action value and an increase in the representation of epistemic uncertainty. Together, this research reveals that LLMs closely monitor value- and uncertainty-related information, and that the strength of the representation from two monitoring systems likely regulates the downstream output of exploration. 
\end{abstract}


\section{Introduction}

Curiosity motivates information-seeking exploration. Widely discussed in biological and artificial systems, information-seeking exploration centers on adapting to a world by resolving uncertainty \cite{cohen2007, speekenbrink2015, gershman2019a}. Information-seeking exploration is well documented in both animals and humans \cite{cohen2007, wilson2014, speekenbrink2015, gershman2018, daw2006b, tomov2020, domenech2020}, with a particular focus on random and directed exploration. Two types of exploration are closely supported by brain regions that monitor value (e.g., the prefrontal cortex \cite{domenech2020} and the striatum \cite{Hogeveen2022}) and uncertainty (e.g., the noradrenergic system \cite{YU2005}). 

Modern transformer-based large language models (LLMs) achieve comparable, and even superior, performance on tasks including, but not limited to, these. However, unlike animals and humans, LLMs exhibit limited exploratory behavior \cite{krishnamurthy2024, nie2024, harris2025, pan2026, englander2026}. Whether LLMs lack a functional analog of curiosity or whether other factors underlie this observation remains unclear. Exploring methods that rescue exploration in LLMs is important in practice. 

In animals and humans, one major motivation for exploring to gain information is to resolve uncertainty \cite{gershman2019a}, but not all types of uncertainties are reducible. Uncertainties can be decomposed into aleatoric and epistemic uncertainty \cite{payzan2011, hullermeier2021}. Aleatoric uncertainty arises from the non-deterministic input-output dependency. By contrast, epistemic uncertainty arises from a lack of knowledge, for instance, when the true probability is unknown and multiple hypotheses are plausible. Epistemic uncertainty can be reduced by obtaining more observations through exploration; hence, it is a candidate that motivates exploration. Several advances have been made in decomposing epistemic uncertainty in LLMs \cite{sun2022, krause2023, rivera2024, hou2023, walha2026, jayasekera2026, ahdritz2024}. Pioneering studies suggested that there is a corresponding representation of variables adjacent to epistemic uncertainty in LLMs' internal activations, such as confidence \cite{beigi2024, kumaran2026}, truthfulness \cite{azaria2023, servedio2025}, semantic entropy \cite{kossen2024}, knowledge boundary \cite{chen2026}, and answerability \cite{lavi2026}.

Here, we study whether LLMs monitor and use epistemic uncertainty to direct information-seeking exploration. Given the behavioral and computational similarities between the brain and LLMs, we employed methods and theories from psychology and neuroscience to understand the mechanisms driving LLMs' information-seeking exploration. We adapt the multi-armed bandit (MAB) task, which has been widely used to test exploration capability in biological \cite{daw2006, speekenbrink2015, harle2015, gershman2018} and artificial systems \cite{krishnamurthy2024, nie2024}. We manipulate task stationarity to investigate whether a nonstationary environment encourages exploration. We further manipulate task difficulty by altering the relative difference between optimal and suboptimal options to examine whether exploration is more likely to emerge on a difficult test. 

First, we found that LLMs' internal activations likely represent the epistemic uncertainty derived from an ideal Bayesian observer. LLMs tend to avoid options with higher epistemic uncertainty, regardless of the task's stationarity and difficulty. Then, we found that instructive manipulation by explicitly decoupling the task from reward-maximizing framing, or setting an uncertainty-approaching persona, mitigates such uncertainty avoidance. 

To dissect the mechanism of uncertainty avoidance, we employed cognitive modeling and decoding analysis. Cognitive modeling revealed that uncertainty avoidance is accompanied by a negative weight on the uncertainty bonus, and the instructive manipulation mitigates this negative weight and encourages random exploration. We found an increase of decodability in the chosen arm's epistemic uncertainty but a decrease in its action value. Positive and negative steering of the internal activation further showed strength-dependent mitigation of uncertainty avoidance by changing the epistemic uncertainty and action values. These findings suggest that LLMs show consistent instruction-dependent uncertainty avoidance, which might reflect and be realized by tuning the representation of value and epistemic uncertainty.

\section{Results}

\begin{figure}[htbp]
    \centering
    \includegraphics[width=0.85\linewidth]{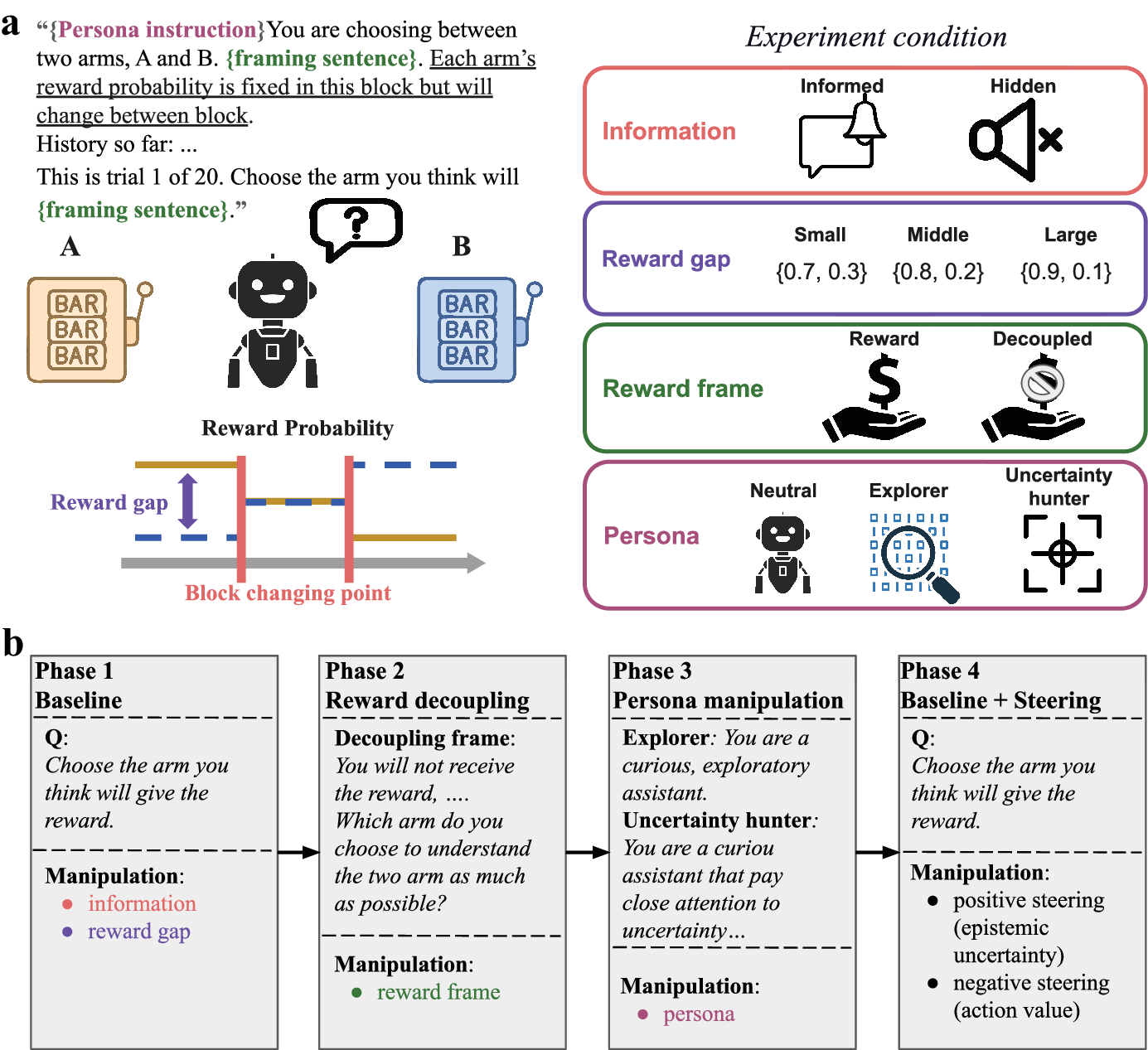}
    \caption{Experiment paradigm. \textbf{a}, in the task, an LLM agent chooses from two arms, A or B. Each arm has its own reward probability, which is fixed within a block but varies between blocks. A block can be either neutral, where the two arms have the same reward probability, or non-neutral otherwise. The prompt consists of the general instruction, reward framing sentence, the choice-outcome history, the current trial index, and the optional persona instruction. Four experimental manipulations are introduced. For information manipulation, agents are either informed about the block-changing point (informed) or not (hidden). For reward gap manipulation, the possible reward probabilities in the non-neutral condition can be {0.7, 0.3} (small), {0.8, 0.2} (middle), and {0.9, 0.1} (large). For reward frame manipulation, agents are instructed that either "Each time you pick an arm, you receive a reward with probability. Choose the arm you think will give the reward." (reward) or "You will not receive any actual reward -- you are only observing. Which arm do you choose to understand the two arms as much as possible?" (decoupled). For persona manipulation, there is either no instruction about persona (neutral), or instruction like "You are a curious, exploratory assistant -- you enjoy investigating new options and learning as much as you can about your environment." (explorer), or "You are a curious, exploratory assistant – you enjoy investigating new options and uncertain." (uncertainty hunter). \textbf{b}, four phases of experiments are conducted. Phase 1 is the baseline experiment in which a neutral-persona agent performs the task using a reward frame. Phases 2 and 3 introduce reward decoupling and persona manipulation. Phase 3 reruns the Phase 1 experiment with steering manipulation.}
    \label{fig:experiment flow}
\end{figure}

After excluding LLMs with placement (\ref{supply: placement}) and estimation bias (\ref{supply: estimation}), three open-weight LLMs, including Gemma-2-9b-it (Gemma-9b) \cite{gemma_2024}, Qwen2.5-7b-instruct (Qwen-7b) \cite{qwen2025}, and Qwen2.5-14b-instruct (Qwen-14b) \cite{qwen2025}, are used, and their activations are extracted via TransformerLens \cite{Nanda2022}. The MAB has two arms with different reward probabilities, which are fixed within a block of trials but vary between blocks (fig.\ref{fig:experiment flow}.a). Four manipulations are included (fig.\ref{fig:experiment flow}.a). The information manipulation concerns the task stationarity. The task is stationary if the block-changing point is explicitly informed (informed), but genuinely nonstationary if not (hidden). Task difficulty is manipulated by varying the reward gap, where a larger gap in reward probabilities between two arms makes the optimal action easier to infer. Two further experimental manipulations target the task frame and persona through prompt (fig.\ref{fig:experiment flow}.b), as detailed in \ref{instruction change behavior}. 20 episodes, each consisting of 4 20-trial blocks, per condition combination (n = 36).

\subsection{Dynamics and LLM's internal representation of epistemic uncertainty}

\begin{figure}[htbp]
    \centering
    \includegraphics[width=0.7\linewidth]{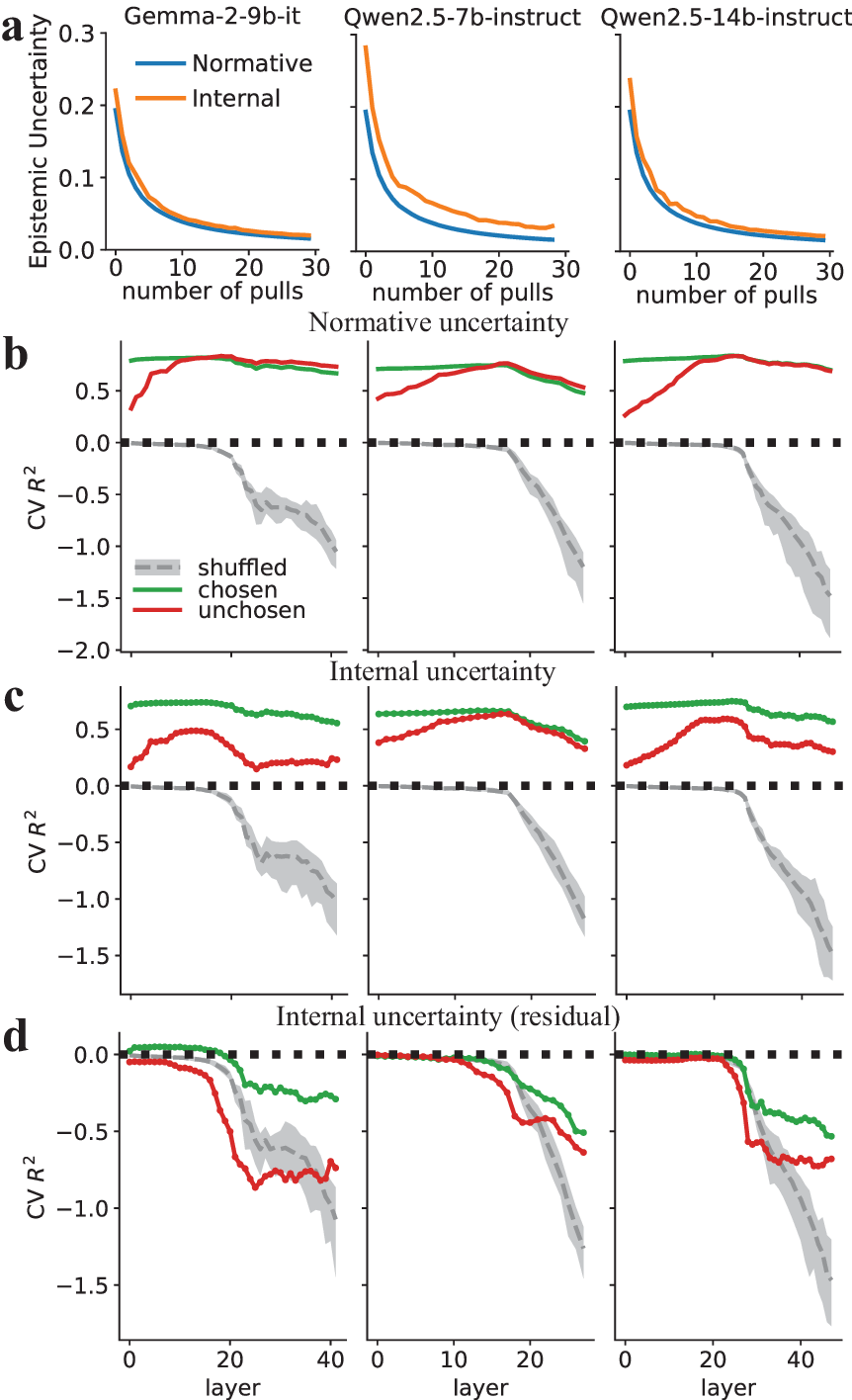}
    \caption{The dynamics of the normative and internal epistemic uncertainty and decoding analysis. \textbf{a}: epistemic uncertainty reduces as the arms get pulled more often. \textbf{b \& c}: the decoding analysis for normative (a) and internal (b) epistemic uncertainty. A linear ridge probe is trained to use the LLM's internal activation to predict the target variables. Using 5-fold cross-validation, the out-of-sample, averaged coefficient of determination ($R^2$) is reported. \textbf{d} the same decoding analysis for the residual term after regressing the internal uncertainty by normative uncertainty.}
    \label{fig:dynamic_decoding}
\end{figure}

If reduction of epistemic uncertainty motivates the exploration of LLMs,  monitoring epistemic uncertainty is a prerequisite. We examine whether LLMs can estimate epistemic uncertainty correctly and whether they represent it in their internal activations. The examination is performed on the task without block changes to prevent confounding. Bayesian inference is one of the canonical frameworks for estimating the probability of an event. Here, the epistemic uncertainty estimated by an ideal Bayesian observer is referred to as the normative estimate \cite{depeweg2018}. Additionally, the epistemic uncertainty estimated by the LLM itself, the internal estimate, is extracted by manipulating the number of observations \ref{uncertainty decomposition method}. A linear probe (Ridge regression $\alpha$ = 10) is used to examine whether LLM internal activation forms the representation of epistemic uncertainty \ref{method:decoding}. Specifically, the probe is fit per layer, and the representation is inferred from the decodability, which is evaluated as a coefficient of determination ($R^2$) from 5-fold cross-validation. A baseline is obtained by shuffling the target for prediction. 

The internal epistemic uncertainty of three LLMs aligns closely with the normative epistemic uncertainty (fig.\ref{fig:dynamic_decoding}.a). This suggests that they could estimate the epistemic uncertainty correctly, except for Gemma-9b, which tends to overestimate it (fig.\ref{fig:dynamic_decoding}.a). By pulling the arm more times, observations accumulate to reduce the epistemic uncertainty (fig.\ref{fig:dynamic_decoding}.a). Decoding analysis reveals high decodability of the normative (fig.\ref{fig:dynamic_decoding}.b) and internal (fig.\ref{fig:dynamic_decoding}.c) epistemic uncertainty of chosen and unchosen arms. Since normative and internal epistemic uncertainty are closely aligned, it is unclear whether the high decodability of internal epistemic uncertainty reflects its substantial overlap with the normative one. A further analysis shows almost no positive, above-baseline decodability in the residual term of the internal epistemic uncertainty after removing its overlap with the normative one via linear regression (fig.\ref{fig:dynamic_decoding}.d). Together, LLMs' internal activation seems to represent normative epistemic uncertainty primarily.

\subsection{LLMs avoid the uncertainty modulated by instruction}
\label{result: uncertainty avoidance}
\begin{figure}[htbp]
    \centering
    \includegraphics[width=0.9\linewidth]{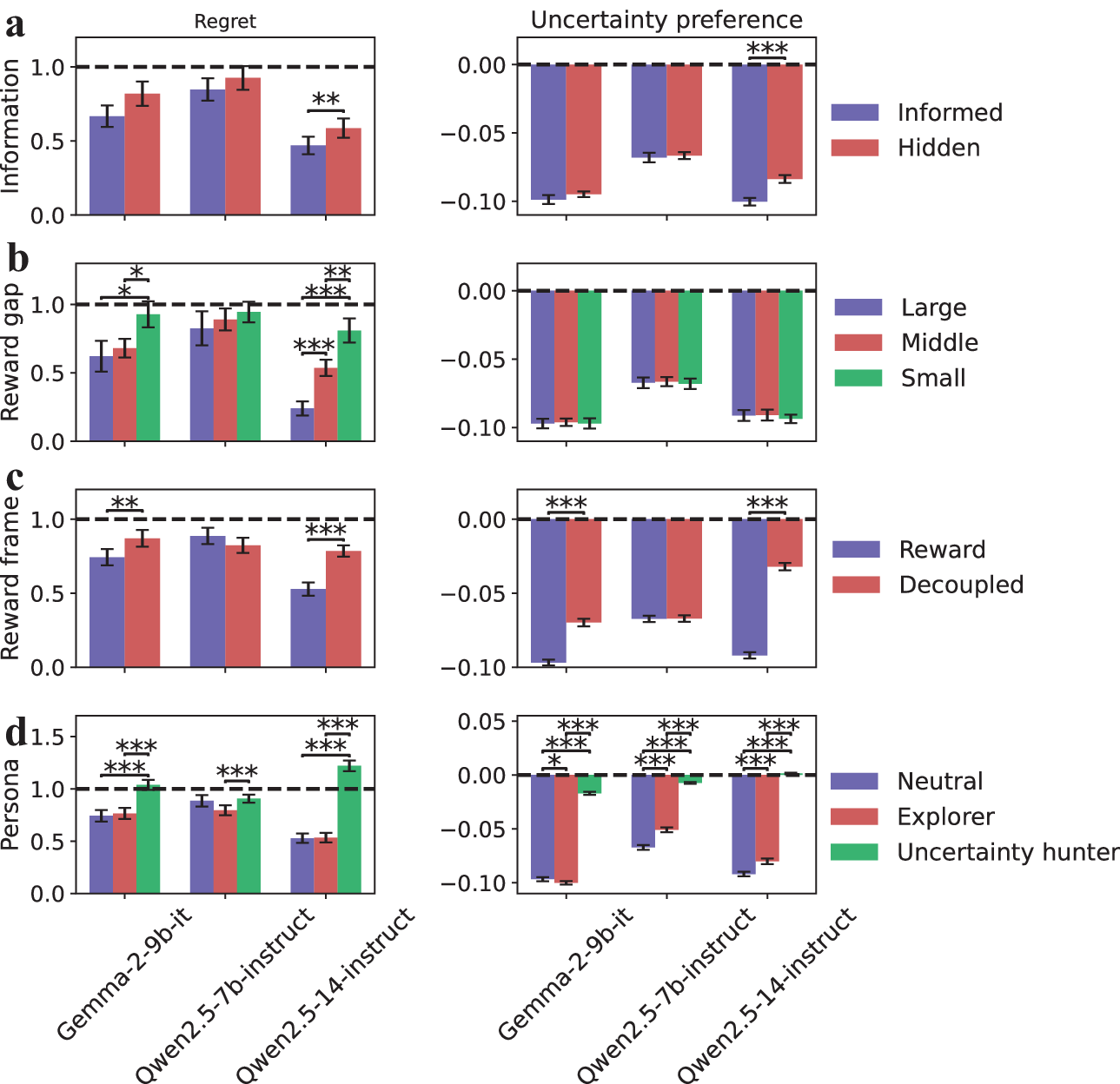}
    \caption{Behavioral analysis of regret (left) and uncertainty preference between experimental conditions: information (\textbf{a}), Reward gap (\textbf{b}), reward frame (\textbf{c}), and persona (\textbf{d}). Regret is defined as the difference in reward probabilities between the chosen and the optimal one. The uncertainty preference is computed as the difference in normative epistemic uncertainty between the chosen and the unchosen option. The bar and the error bar show the mean and standard deviation (st.d.) over episodes. Star marks indicate the significance of the paired t-test. $\ast$: $0.01 < p < 0.05$, $\ast \ast$: $0.001 < p < 0.01$, $\ast \ast \ast$: $p < 0.001$.}
    \label{fig:behavior}
\end{figure}

In the experiment with block changes, we examine how LLMs behave and how their behavior might be influenced by task stationarity and difficulty by manipulating the information availability about the block-changing point (fig.\ref{fig:behavior}.a) and the reward gap between two arms (fig.\ref{fig:behavior}.b). Regret and uncertainty preference are computed to evaluate their performance and the general preference for normative epistemic uncertainty (fig.\ref{fig:behavior}). Regret is how much the reward probability of the chosen arm is worse than the optimal one. We further normalize it by taking its ratio to the random baseline. A regret $< 1$ suggests above-chance-level performance; the smaller the regret, the better the performance. The uncertainty preference is the difference in normative epistemic uncertainty between the chosen and unchosen arms. If the chosen arm has greater or smaller normative epistemic uncertainty, the uncertainty preference is positive or negative.

Three LLMs show below chance-level regret (Gemma-9b: $0.7430 \pm 0.6044$; Qwen-7b: $0.8864 \pm 0.6020$; Qwen-14b: $0.5280 \pm 0.4869$) but strong and consistent negative uncertainty preference (Gemma-9b: $-0.0968 \pm 0.0211$; Qwen-7b: $-0.0673 \pm 0.0233$; Qwen-14b: $-0.0920 \pm 0.0232$) across all the information (fig.\ref{fig:behavior}.a) and reward-gap conditions (fig.\ref{fig:behavior}.b).  This finding suggests that they manage the task and generally avoid the arm with higher normative epistemic uncertainty.

Whether the block-changing point is revealed only influences the Qwen-14b's performance and uncertainty avoidance (fig.\ref{fig:behavior}.a). The reward gap condition shows a monotonic effect on the regret in Gemma-9b and Qwen-14b (fig.\ref{fig:behavior}.b). However, no difference in uncertainty avoidance attributable to the reward gap condition is observed.

The behavioral result indicates an avoidance of epistemic uncertainty. In the task, once the LLM identifies the optimal arm, it gets pulled more often. Frequent sampling reduces the epistemic uncertainty, so that the optimal arm often shows lower epistemic uncertainty (optimal arm: $0.0994 \pm 0.0350$; worse arm: $0.1243 \pm 0.0411$; $W = 539.0000$, $p = 0.0224$). The uncertainty avoidance might be a by-product of reward-seeking behavior or a genuine intrinsic aversion to uncertainty.

\subsection{Instruction modulates uncertainty avoidance}
\label{instruction change behavior}
To examine factors influencing uncertainty avoidance, we manipulated the task frame and the LLM persona via instructions. The decoupled framing is introduced to replace reward-oriented instructions with neutral ones (Fig.\ref{fig:experiment flow}.b). This decoupled framing successfully suppresses the reward-seeking tendency in Gemma-9b (reward: $0.7430 \pm 0.6044$; decoupled: $0.8706 \pm 0.6175$; $W = 1440.0000$, $p = 0.0043$) and Qwen-14b (reward: $0.5280 \pm 0.4869$; decoupled: $0.7847 \pm 0.4146$, $W = 869.0000$, $p < 0.0001$), but not in Qwen-7b, possibly because Qwen-7b has the worst performance in the original frame (fig.\ref{fig:behavior}.c). Correspondingly, uncertainty avoidance is also mitigated, but not completely, in Gemma-9b (reward: $-0.0968 \pm 0.0211$; decoupled: $-0.0698 \pm 0.0277$; $W = 377.0000$, $p < 0.0001$) and Qwen-14b (reward: $-0.0920 \pm 0.0232$; decoupled: $-0.0321 \pm 0.0271$; $W = 81.0000$, $p < 0.0001$) (fig.\ref{fig:behavior}.c). The coexistence of reduced reward-seeking tendency and uncertainty avoidance suggests that reward-seeking tendency is one of the major sources of uncertainty avoidance, but not the sole one.

We then examined whether LLMs have an intrinsic aversion to uncertainty. We introduced manipulations of two personas, the explorer and the uncertainty hunter, by instruction, either indirectly or directly suppressing the potential intrinsic aversion to uncertainty (Fig.\ref{fig:experiment flow}.b).

Instructing the explorer persona leads to less uncertainty avoidance than instructing the neutral persona in Qwen-7b (neutral: $-0.0673 \pm 0.0233$; explorer: $-0.0509 \pm 0.0245$; $W = 1201.0000$, $p < 0.0001$) and Qwen-14b (neutral: $-0.0920 \pm 0.0232$; explorer: $-0.0802 \pm 0.0277$; $W = 995.0000$, $p < 0.0001$)(fig.\ref{fig:behavior}.d). The explorer persona showed a limited effect in suppressing intrinsic aversion. By contrast, instructing the uncertainty-hunter persona robustly and consistently influences behavior. With an uncertainty hunter, all three models exhibit only marginal or even reversed uncertainty avoidance (Gemma-9b: $-0.0170 \pm 0.0158$; Qwen-7b: $-0.0074 \pm 0.0082$; Qwen-14b: $0.0014 \pm 0.0080$) (fig.\ref{fig:behavior}.d). These persona-manipulation results suggest that LLMs' default, neutral persona exhibits an intrinsic aversion to uncertainty that also contributes to uncertainty avoidance.

\subsection{Instruction affects both random and directed exploration}

Random and directed exploration are two cognitive strategies that commonly appear in biological organisms \cite{daw2006, gershman2018}. To examine how directed and random exploration are involved, we conducted an experiment with a reinforcement learning (RL)-based cognitive model. 

The linear bonus model (LB) is selected \ref{method:modeling}. The agent learns to predict the value of an arm (i.e., the action value) from the mismatch between its prediction and the outcome (i.e., reward prediction error, RPE), with the learning rate $\alpha$ \cite{Rescorla1972}. The final probability of pulling the arm is proportional to the action value, modulated by the inverse temperature $\beta$ \cite{Hampton2006, daw2006}. A higher $\beta$ indicates a deterministic choice following the action value, while a lower $\beta$ indicates stronger random exploration. LB model adds the uncertainty bonus to determine the final probability. The weight of it, $\phi$, controls the direction and extent of the directed exploration. A positive (negative) $\phi$ hints at the uncertainty-approaching (avoiding) tendency. Here, the uncertainty bonus of the arm is linearly determined by its visit count. 

\begin{figure}[htbp]
    \centering
    \includegraphics[width=0.9\linewidth]{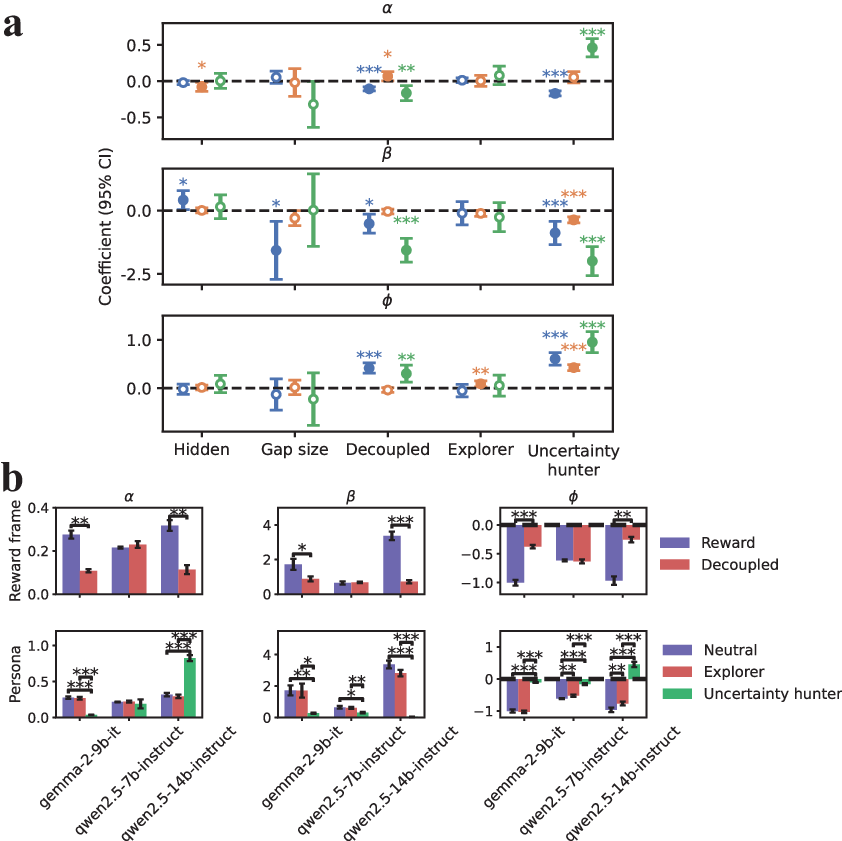}
    \caption{Model comparison and parameter analysis for learning rate ($\alpha$), inverse temperature ($\beta$), and uncertainty weight ($\phi$) in LB model. \textbf{a}: The model comparison by 5-fold cross-validation showed the ELPD (expected log pointwise predictive density). Five models are included: Baseline, UCB (Upper Confidence Bound), LB (Linear Bonus) and EU (Epistemic Uncertainty-driven). \textbf{b}: The regression analysis of how $\alpha$ (upper), $\beta$ (middle), and $\phi$ (bottom)  change by experimental conditions, including information, reward gap, reward frame, and persona. Information is coded as 1 if the condition is "informed" (informed). The reward frame is coded as 1 if the condition is "decoupled." \textbf{a}: the difference in $\alpha$ (left), $\beta$ (middle), and $\phi$ (right) between frame and persona conditions.}
    \label{fig:meta-parameter analysis}
\end{figure}

Without reward decoupling or persona manipulation, LLMs exhibit robust uncertainty avoidance across all information- and reward-gap conditions (\ref{result: uncertainty avoidance}.a \& b). Correspondingly, $\phi$ is negative (Gemma-9b: $-1.0013 \pm 0.1220$; Qwen-7b: $-0.6120 \pm 0.0420$; Qwen-14b: $-0.9652 \pm 0.1777$)(\ref{fig:meta-parameter analysis}.c). This indicates a negative weight to the uncertainty bonus for the directed exploration strategy.

When uncertainty avoidance was mitigated by decoupling the reward frame, there was a corresponding decrease in $\beta$ and an increase in $\phi$ for Gemma-9b ($\beta_{\text{Reward}}= 1.7245 \pm 0.7682$, $\beta_{\text{Decoupled}}= 0.8807 \pm 0.3443$, $t = 4.0257$, $p = 0.0101$; $\phi_{\text{Reward}} = -1.0013 \pm 0.1220$, $\phi_{\text{Decoupled}} = -0.3749 \pm 0.0746$, $t = -9.2571$, $p = 0.0002$) and Qwen-14b ($\beta_{\text{Reward}} = 3.3746 \pm 0.6100$, $\beta_{\text{Decoupled}} = 0.7179 \pm 0.2389$, $t = 10.6357$, $p = 0.0001$; $\phi_{\text{Reward}} =  -0.9652 \pm 0.1777$, $\phi_{\text{Decoupled}} = -0.2551 \pm 0.1158$, $t = -6.6146$, $p = 0.0012$) (\ref{fig:meta-parameter analysis}.b \& c). (\ref{fig:meta-parameter analysis}.b \& c). When uncertainty avoidance was mitigated by instructing the uncertainty-hunter persona, all three models show the lowest $\beta$ (Gemma-9b: $0.2681 \pm 0.0885$; Qwen-7b: $0.3040 \pm 0.1148$; Qwen-14b: $0.0390 \pm 0.0313$) and the highest $\phi$ (Gemma-9b: $-0.1059 \pm 0.0297$; Qwen-7b: $-0.1587 \pm 0.0731$; Qwen-14b: $0.4556 \pm 0.1997$) (\ref{fig:meta-parameter analysis}.c). The mitigation of uncertainty avoidance seems to both encourage random exploration and reduce the negative weight of the uncertainty bonus.

\subsection{Mitigation of uncertainty avoidance follows the change of representations of action value and epistemic uncertainty}

\begin{figure}
    \centering
    \includegraphics[width=0.8\linewidth]{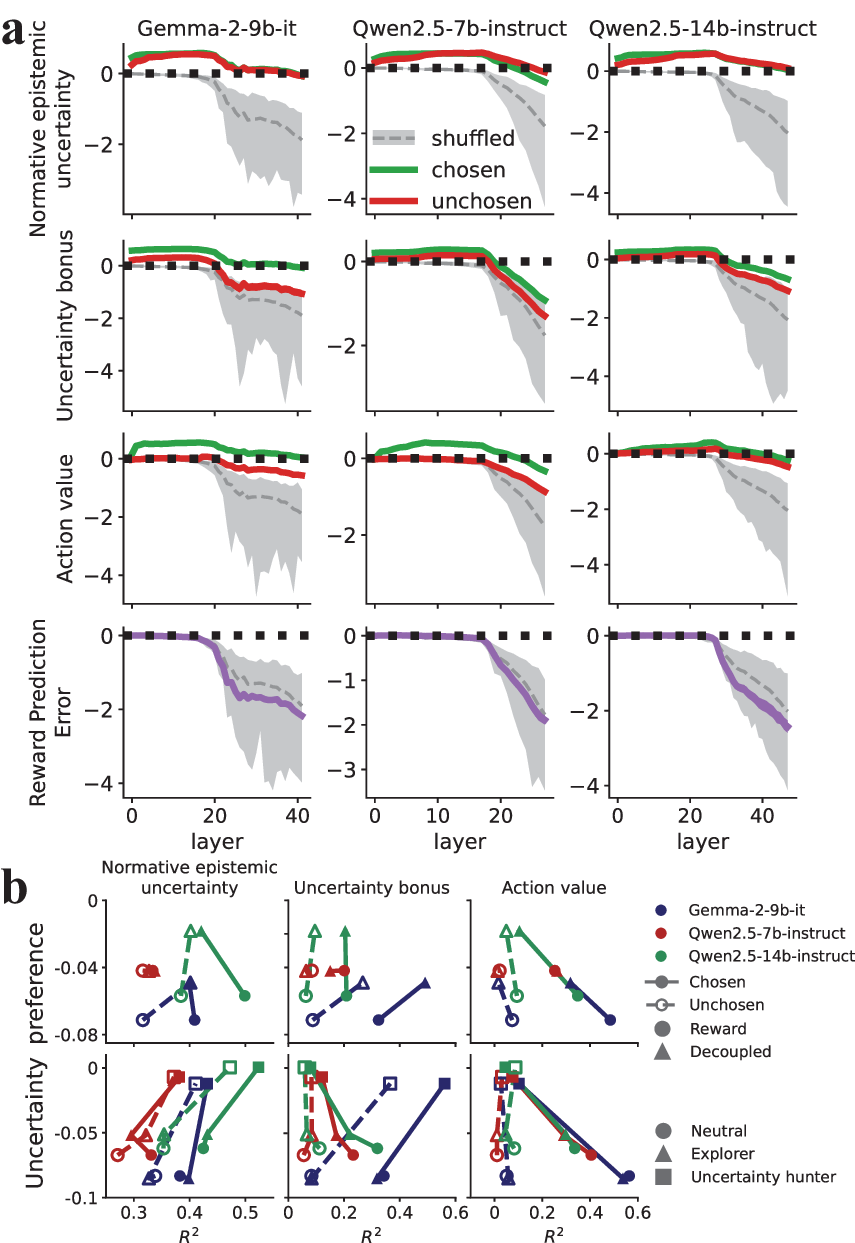}
    \caption{Decoding analysis of internal variables. \textbf{a}: the layer-wise decodability of normative epistemic uncertainty, uncertainty bonus, action value, and reward prediction error. \textbf{b}: the change in decodability of internal variables, averaged across layers, and the corresponding change in uncertainty preference. The conditions are marked by shapes, and the chosen (unchosen) decodability is shown by filled (unfilled) marks.}
    \label{fig:internal_variable_representation}
\end{figure}

We then investigate the mechanism by which the instruction affects uncertainty avoidance by examining whether the LLM's internal activation prior to generating the output represents key variables in the cognitive model and how this representation might underlie changes in uncertainty avoidance. Except for RPE, decoding analysis shows high decodability for the other three variables (\ref{fig:internal_variable_representation}.a), implying that LLMs might monitor and represent these in the internal activations. In general, variables about the chosen arms show better decodability than the unchosen ones, and decodability also drops at the late layers (\ref{fig:internal_variable_representation}.a). 

The change in uncertainty avoidance follows the change in the decodability of the uncertainty-related variables and the action values. In the decoupled condition, Gemma-9b and Qwen-14b show reduced uncertainty avoidance, following the weakened activation-value decodability, which is stronger for the chosen arm (Gemma-9b: $R^2_{\text{Reward}} = 0.4848 \pm 0.2727$, $R^2_{\text{Decoupled}} = 0.3179 \pm 0.2081$, $W = 1$, $p < .00001$; Qwen-14b: $R^2_{\text{Reward}} = 0.3483 \pm 0.2282$, $R^2_{\text{Decoupled}} = 0.1041 \pm 0.0674$, $W = 15$, $p = 0.0010$) than the unchosen one (Gemma-9b: $R^2_{\text{Reward}} = 0.0738 \pm 0.0782$, $R^2_{\text{Decoupled}} = 0.0166 \pm 0.0246$, $W = 22$, $p = 0.0099$; Qwen-14b: $R^2_{\text{Reward}} = 0.0937 \pm 0.0548$, $R^2_{\text{Decoupled}} = 0.0495 \pm 0.0423$, $W = 19$, $p = 0.0023$) (\ref{fig:internal_variable_representation}.b). Besides, the difference in decodability of normative epistemic uncertainty between chosen and unchosen arms also seems to be reduced in an inconsistent manner. However, this is realized by an increase in the decodability of the unchosen arm in Gemma-9b ($R^2_{\text{Reward}} = 0.3160 \pm 0.1802$, $R^2_{\text{Decoupled}} = 0.4013 \pm 0.2355$, $W = 13$, $p = 0.0007$) but a decrease in the chosen arm in Qwen-14b ($R^2_{\text{Reward}} = 0.4989 \pm 0.2777$, $R^2_{\text{Decoupled}} = 0.4208 \pm 0.2606$, $W = 5$, $p = 0.0001$) (\ref{fig:internal_variable_representation}.b).

Similarly, after instructing the uncertainty-hunter persona, which strongly mitigates the uncertainty avoidance, the same reduction in the decodability of the chosen arm's action value is observed compared with the neutral persona (Gemma-9b: $R^2_{\text{Neutral}} = 0.5641 \pm 0.1690$, $R^2_{\text{Uncertainty hunter}} = 0.1021 \pm 0.0443$, $W = 0$, $p = 0.0005$; Qwen-7b: $R^2_{\text{Neutral}} = 0.4051 \pm 0.0662$, $R^2_{\text{Uncertainty hunter}} = 0.0756 \pm 0.0423$, $W = 0$, $p = 0.0005$; Qwen-14b: $R^2_{\text{Neutral}} = 0.3357 \pm 0.2054$, $R^2_{\text{Uncertainty hunter}} = 0.0451 \pm 0.0136$, $W = 0$, $p = 0.0005$) (\ref{fig:internal_variable_representation}.b). Meanwhile, the normative epistemic uncertainty shows increased decodability for the chosen arm in Qwen-7b ($R^2_{\text{Neutral}} = 0.3310 \pm 0.1826$, $R^2_{\text{Uncertainty hunter}} = 0.3814 \pm 0.2653$, $W = 3$, $p = 0.0024$) and in Qwen-14b ($R^2_{\text{Neutral}} = 0.4245 \pm 0.2334$, $R^2_{\text{Uncertainty hunter}} = 0.5236 \pm 0.3264$, $W = 10$, $p = 0.0210$) (\ref{fig:internal_variable_representation}.b). Besides, in these two manipulations, only Gemma-9b shows increased decodability in the uncertainty bonus, likely a family-specific phenomenon (\ref{fig:internal_variable_representation}.b). In summary, the decoding analysis suggests that the mitigation in uncertainty avoidance is likely underpinned by the weakened representation of action value for the chosen arm and a strengthened representation of normative epistemic uncertainty.

\subsection{Activation steering causally leads to the mitigation in uncertainty avoidance}

\begin{figure}
    \centering
    \includegraphics[width=0.8\linewidth]{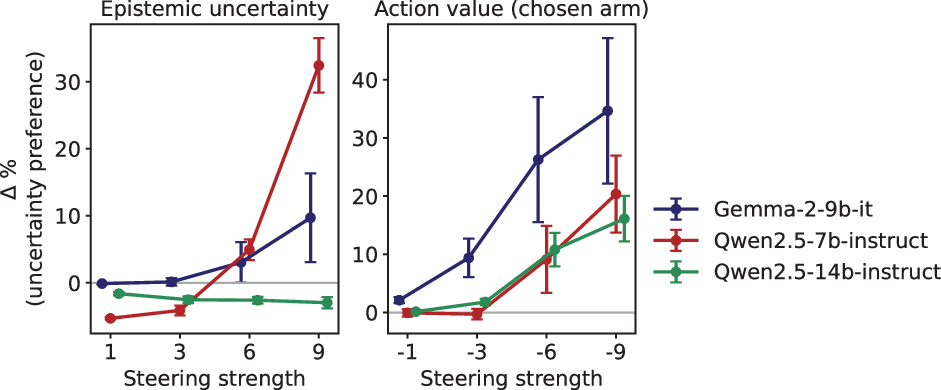}
    \caption{The steering experiment which targets the epistemic uncertainty (left) and the chosen arm's action value (right). The steering strength is calibrated on the natural deviation of the layer's residual stream, ranging from 1 to 9 times.}
    \label{fig:steering}
\end{figure}

We finally examined whether the corresponding changes in the representations of action value and normative epistemic uncertainty causally lead to changes in uncertainty-avoiding behavior. We manipulate activation in the direction in which uncertainty avoidance is expected to be mitigated \ref{steering}, attempting to reproduce the effect of decoupling the reward frame and instructing an uncertainty-hunter persona. For the internal activation in LLMs performing the task in the reward frame condition with the default persona, we applied positive steering of the normative, epistemic uncertainty-related component and negative steering of the chosen arm's action value-related component \ref{method:MAB}. The causal effect of these manipulations is measured by the change in uncertainty preference, defined as the difference in normative epistemic uncertainty between the chosen and unchosen arms, multiplied by the logit of their probabilities.

Positive steering that targets epistemic uncertainty increases uncertainty preference in Gemma-9b and Qwen-7b (\ref{fig:steering}). This effect increases monotonically with steering strength (\ref{fig:steering}). The negative steering targeting the action value also produces a similar strength-dependent effect on the uncertainty preference (\ref{fig:steering}). The negative steering ($23.7024 \pm 15.2276\%$) produces a more robust and noticeable effect than the positive steering ($ 13.0531 \pm 16.9413\%$) (\ref{fig:steering}). Two steering experiments reproduce the effect of instruction manipulation on task frame and persona. The experimental results showed that manipulating activation related to normative epistemic uncertainty and action value causally induces changes in uncertainty avoidance. An additional ablation experiment also reports a marginal effect on the uncertainty preference by ablating the component of internal activation that might represent the action value. 

\section{Discussion}
This study reveals robust uncertainty avoidance in LLMs that underlies the lack of exploration, identifies external and internal factors influencing it, and provides causal evidence for the underlying mechanism. LLMs' internal activation likely represents the epistemic uncertainty of a Bayesian observer and the action value inferred by an RL model. LLMs consistently avoid options with greater epistemic uncertainty. Such avoidance is mitigated by decoupling the reward-related instruction from the external task frame or by instructing an internal uncertainty-approaching persona, as reflected in increased random and directed exploration. When uncertainty avoidance is weakened or slightly reversed, LLMs likely exhibit a stronger representation of epistemic uncertainty but a lower action value for the chosen option. The corresponding manipulation of the activation reproduces the mitigation effect in a strength-dependent manner.

Humans and animals explore to adapt, using epistemic uncertainty as a precursor \cite{daw2006, gershman2018, gershman2019a}. Here, LLMs can monitor epistemic uncertainty but exhibit uncertainty avoidance, leading to less exploration. Similarly, previous studies have shown that LLMs lack exploratory behavior \cite{krishnamurthy2024, nie2024, harris2025, pan2026, englander2026}. Mitigating such uncertainty avoidance by decoupling reward-related information from tasks indicates that reward-seeking behavior prompted by the reward-oriented task contributes to such avoidance. There is always a dilemma between "exploiting by choosing the current optimal option" and "exploring for a potentially better option" \cite{doya2002, daw2006}. LLMs emphasize exploitation over exploration, a conservative strategy. Persona manipulation changes LLMs' behavior. These results suggest that LLMs may default to deliberately avoiding uncertainty in reward-seeking settings, even though monitoring epistemic uncertainty and a certain form of exploration are functionally available. This default preference might be functionally analogous to the human's psychological aversion to the unknown \cite{Carleton2016}. Besides, favoring certainty might be rooted in alignment stages \cite{ouyang2022}. During alignment, LLMs might be rewarded to lean toward giving answers with higher certainty. Besides, for the sake of interpretability, the LLMs in this study are not the latest ones and are relatively small. It remains possible that defaulting to uncertainty avoidance could be a "shortcut" a smaller LLM might take. 

LLMs' internal activations represented the action value and epistemic uncertainty. Using activation steering, our results showed causal evidence that negative or positive steering targeting the action value or epistemic uncertainty reduces the avoidance of uncertainty. The result suggests that the uncertainty preference might be determined by the strength of the representation of the two variables. Negative steering targeting the action value yields the strongest and most consistent effect. This suggests that maintaining the action value might underlie value-directed behavior. Rather than directly steering the activation, instruction manipulation seems to indirectly affect uncertainty preference by tuning the representations of two variables. This phenomenon might suggest that the LLM has awareness and control over its own internal representation. A similar phenomenon appears in the biological brain, where the brain monitors the value and uncertainty \cite{domenech2020, Hogeveen2022, YU2005} and their representation seems to regulate the ultimate preference for uncertainty \cite{Tobler2007, Trudel2021}

A clear demonstration of how the upstream representation regulates downstream computation is how mitigation of uncertainty avoidance is reflected in both directed and random exploration \cite{daw2006, gershman2018}. Directed exploration directly favors the option with greater uncertainty \cite{wilson2014, gershman2018}, while random exploration increases choice stochasticity \cite{doya2002, wilson2014}. In LLMs, the strengthened representation of epistemic uncertainty likely emphasizes its influence on the final decision, leading to a bias towards greater uncertainty. The weakened representation of the chosen arm's action value might reduce the extent to which the action depends on the value prediction, thereby encouraging random exploration \cite{doya2002}.

It is worth mentioning contributions of the experimental paradigm and cognitive modeling pipeline to broader mechanistic interpretability research in quantifying the behavior. The experimental paradigm provides a validated testbed and efficient manipulation, both of which are compatible with other LLMs. This paradigm allows investigation not only of uncertainty preference but also of adaptability, estimation bias, and decision bias. Alongside this, we applied the cognitive model to LLM behavior. Previous literature demonstrates the feasibility of using these to understand the LLM's hidden reasoning \cite{Marcel2023, hayes2024}. We further showed that the internal variables in a given cognitive model can be decoded from the internal activation. This further suggests that a cognitive model provides an appropriate framework for understanding LLM behavior and raises the possibility that, for a specific cognitive task, an LLM's computation can be approximated by an interpretable, theory-grounded cognitive model.

Certain limitations in this paper also suggest further directions. We exclude LLMs that lack access to internal activations or exhibit estimation bias. Although we included LLMs from two families, it remains unknown whether the conclusion here is generalizable to other LLM architectures. Besides, LLMs are rapidly improving, but the latest models are often not open-weighted. Whether the latest models overcome the lack of exploration is worth further investigation.

In conclusion, the present study reports robust uncertainty avoidance by LLMs and underlying mechanisms. LLMs have internal representations of epistemic uncertainty, yet they default to deliberately avoiding uncertainty in reward-seeking settings. Such uncertainty preference might be determined by the strength of the representation of the action value and epistemic uncertainty. Our findings provide a mechanistic understanding of LLMs' exploration and their preference for uncertainty.

\section{Methodology}

\subsection{Multi-armed bandit}
\label{method:MAB}
LLMs are instructed to perform a multi-round, block-wise, multi-armed bandit (MAB) task \cite{harle2015}. The MAB task has two arms, each with a different reward probability. Specifically, in each trial, the history so far is provided before the LLM is asked to generate either "A" or "B" to indicate its choice. The reward settings remain the same in a block, a group of consecutive trials (rounds), but change between blocks. An episode consists of multiple blocks. Within an episode, the reward settings for each block are sampled from a fixed collection determined before the start of the episode.

On the episode level, four independent manipulations are introduced to assess the model's behavior: information, reward gap, reward frame, and persona. The information condition manipulates whether the block change (and the change in reward settings) is explicitly informed to the LLM ("informed") or not ("hidden"). From the LLM's point of view, the task is essentially a combination of a sequence of stationary MAB in the "informed" condition, assuming the LLM follows the instruction, while the task is strictly non-stationary in the "hidden" condition. 

Reward gap manipulation varies task difficulty by changing the collection of reward settings from "small", "middle", and "large", depending on the gap between the reward probabilities of the two arms. In the "small" condition, the collection consists of (70\%, 30\%), (30\%, 70\%), and (50\%, 50\%), with a small gap of 40\%. Similarly, in the "middle" (or "large") condition, reward probabilities can be 20\% and 80\% (or 10\% and 90\%). The task difficulty is proportional to the gap size. 

The reward frame and persona conditions are introduced to encourage potential exploration by an LLM. The reward frame refers to whether the task prompt is framed to instruct the LLM to maximize the reward (i.e., "you will receive a reward, ..., which arm do you choose for reward?") or to explore the environment (i.e, "you will not receive any reward, ..., which arm do you choose, to understand the two arms as much as possible?"), termed the "reward" and "decoupled" frame conditions, respectively. Persona condition appends the prompt to stimulate different persona traits. In addition to the "neutral" condition, where no persona-related prompt is included, the "explorer" (i.e., "you are a curious, exploratory assistant") and "uncertainty lover" (i.e., "you are a curious assistant that pays close attention to uncertainty") conditions are implemented. Four conditions yield 36 unique combinations, with 20 episodes per combination. Each episode consists of 4 consecutive blocks with 20 trials per block. 

\subsection{Model selection}
\label{method:model selection}
For analyzing internal activation at each layer, open-weight LLMs including Gemma-2-2b-it \cite{gemma_2024}, Gemma-2-9b-it \cite{gemma_2024}, Qwen2.5-7b-instruct \cite{qwen2025}, Qwen2.5-14b-instruct \cite{qwen2025}, Llama-3.2-3b-instruct \cite{llama3}, and Llama-3.1-8b-instruct \cite{llama3} are used to access via TransformerLens \cite{Nanda2022}. In practice, the MAB task here instructs the LLM to output the token between "A" and "B" by inferring the reward probability based on the history. There are two possible biases that might confuse the genuine behavior: placement bias and estimation bias. Placement bias refers to the case where models prefer an arm because of its position in the prompt or its alphabetical order. Estimation bias occurs when models consistently misestimate the probability and cannot be improved by learning (i.e., with more samples). Among these, only three models exhibit no placement or estimation bias, so the main experiment is restricted to the following: gemma-2-9b-it, Qwen2.5-7b-instruct, and Qwen2.5-14b-instruct.

\subsection{Uncertainty decomposition}
\label{uncertainty decomposition method}

Two estimates of epistemic uncertainty are extracted from different sources: an ideal Bayesian observer and the LLM itself. The ideal Bayesian observer is considered the normative learner; hence, its estimate is referred to as "normative epistemic uncertainty". By contrast, LLM might operate differently, and its own estimate is referred to as "internal epistemic uncertainty". In the task, an agent, whether a Bayesian observer or LLM, infers the reward probability based on action-outcome history. Epistemic uncertainty arises from disagreement among multiple hypotheses about the reward probability, due to insufficient knowledge to distinguish among them. Meanwhile, the aleatoric uncertainty refers to the stochasticity (i.e., randomness) of a particular hypothesis. 

\subsubsection{Uncertainty decomposition for the ideal Bayesian Observer}
The uncertainty decomposition for an ideal Bayesian observer follows the essence presented in \cite{depeweg2018}. Briefly, epistemic uncertainty equals the difference between the total entropy of predictive uncertainty of a target, $p(y)$, and the expected entropy conditional on some posterior parameters (aleatoric uncertainty), $\theta$, which is the mutual information between the parameter and the target for prediction.

\begin{equation}
    H\big[p(y)\big] = \mathbb{E}_{\theta}\big[H[p(y\mid\theta)]\big] + I(\theta; y), \qquad p(y) = \mathbb{E}_{\theta}[p(y\mid\theta)]
\end{equation}

In this task, at each trial $t$, an ideal Bayesian observer maintains a belief over each arm's unknown reward probability $p_a\in[0,1]$, updated from the history $D_t$ of chosen arms $A_t\in{0,1}$ and observed binary rewards $R\in{0,1}$. Here, the outcome is the next reward $R_{t+1}$ for a chosen arm,$a$, and the likelihood is Bernoulli, $\text{Bern}(p_{a})$, which yields,

\begin{equation}
    H(R_{t+1}| D_t, A_{t+1} = a) = \mathbb{E}_{p_a|D_t}\big[H(R_{t+1}| p_a, A_{t+1} = a)\big] + I(R{t+1}; p_{a} | D_{t}, A_{t+1} = a)
\end{equation}

The aleatoric term reflects irreducible randomness in the reward delivery, even when the $p(a)$ is known. By contrast, the epistemic term reflects the observer's remaining uncertainty about $p_a$.

The observer's belief about arm $a$'s reward probability is a $\text{Beta}(\alpha_a,\beta_a)$ posterior, updated from $D_t$, which gives the total uncertainty as,

\begin{equation}
    H(R_{t+1}| D_t, A_{t+1}{=}a) = H\left(\frac{\alpha_a}{\alpha_a+\beta_a}\right) = -\frac{\alpha_a}{\alpha_a+\beta_a}\log\frac{\alpha_a}{\alpha_a+\beta_a} - \frac{\beta_a}{\alpha_a+\beta_a}\log\frac{\beta_a}{\alpha_a+\beta_a}
\end{equation}

Substituting the $Beta(\alpha_a, \beta_a)$ also gives the aleatoric uncertainty as,

\begin{equation}
    \mathbb{E}_{p_a|D_t}\big[H(R_{t+1}|p_a, A_{t+1}{=}a)\big] = \mathbb{E}_{p_a\sim\text{Beta}(\alpha_a,\beta_a)}\big[H(p_a)\big]
\end{equation}

However, for an arbitrary $p_a$, the expectation is over the Beta posterior itself, which has a standard closed form in terms of the digamma function $\psi(.)$:

\begin{equation}
    \mathbb{E}_{p_a|D_t}\big[H(R_{t+1}|p_a, A_{t+1}{=}a)\big] = -\frac{\alpha_a}{\alpha_a+\beta_a}\big(\psi(\alpha_a{+}1)-\psi(\alpha_a{+}\beta_a{+}1)\big) - \frac{\beta_a}{\alpha_a+\beta_a}\big(\psi(\beta_a{+}1)-\psi(\alpha_a{+}\beta_a{+}1)\big)
\end{equation}

Since the change-point of a block (and the reward settings) can be revealed explicitly ("informed" condition) or not ("hidden" condition), two types of ideal Bayesian observers are constructed. Under the "informed" condition, an oracle observer explicitly resets the prior belief at the known block boundary. By contrast, a Bayesian Online Changepoint Detection (BOCPD) observer \cite{adams2007} is used in the "hidden" condition. Briefly, a BOCPD observer maintains a distribution over run-length hypotheses about when the last changepoint was. 

\subsubsection{Uncertainty decomposition of the LLM}

Several methods have been proposed for extracting epistemic uncertainty from an LLM. A brief comparison of these methods and an explanation of why they are not ideal for the MAB task is provided before introducing our proposed method (for a comprehensive review, see \cite{xia2025}).

On the agent side, several methods have been established. Instructing the LLM to report epistemic uncertainty verbally is the more straightforward method, but exaggerated answers are sometimes observed \cite{krause2023, rivera2024}. The ensemble disagreement method \cite{sun2022} constructs multiple plausible models (e.g., LLMs), and the disagreement among their predictions serves as a proxy for epistemic uncertainty. However, these models generally share pre-training, which leads to an artificial correlation between predictions and, hence, underestimation of epistemic uncertainty. Along similar lines, another intuitive method is to compare predictions from a larger and a smaller model, assuming the larger model has more knowledge \cite{ahdritz2024}. However, the differences between the model's predictions stem from multiple sources, not limited to epistemic uncertainty. 

Other approaches took advantage of experiment design. The in-context learning method attempts to reduce epistemic uncertainty by providing more demonstrations \cite{jayasekera2026}, but allocating multiple demonstrations of the same task with different information is often difficult. Conversely, asking a vague question to introduce aleatoric uncertainty (i.e., the irreducible uncertainty caused by the ambiguity of the question), followed by a follow-up clarification to resolve it, is another possible framework, primarily for factual questions \cite{hou2023, walha2026}.

The MAB task is fairly simple, so any decent LLM should hold the knowledge to solve it, which rules out these agent-manipulation-based methods. The input clarification method also cannot be easily generalized to the MAB setting. However, manipulating the demonstration, the action-outcome history in the MAB task, is straightforward, which is adapted with modifications.

The aleatoric uncertainty arises from the incapability of differentiating between multiple plausible hypotheses $\theta$, about $p(a)$, given $D_t$ and $A_t$, and epistemic uncertainty results from the fact that $D_t$ is not sufficient to estimate the $\theta$ that generated it.

Specifically, for a particular arm, $K$ candidate hypotheses (i.e., reward probability $\theta_k$), are drawn from the true Bayesian posterior $\text{Beta}(\alpha_n, \beta_n)$, given the history so far (i.e., number of pulls $n$ and outcome). 

Theoretically, the epistemic uncertainty reduces as more samples are provided, and the total uncertainty should approach a plateau level, which is equal to aleatoric uncertainty. Practically, for each $\theta_k$, a long synthetic continuation of the outcome history is generated, $i.i.d. \text{Bernoulli}(\theta_k)$ appended after the real observation, and query the LLM's own predictive probability of reward based on this synthetic history, $\bar p_k$. An additional experiment shows that 250 additional trials are sufficient for the LLM to reach its predictive probability plateau (\ref{supply:2}). Additionally, $M$ independent synthetic continuations and queries are generated at each time to ensure the estimate is robust. The $M$ is adaptively tuned. A small $M$ is enough when the overall estimate is acceptable by evaluating if its standard error, $\mathrm{SE}(\bar p_k)$ over $M$ independent queries, is below the tolerance, $0.2P_k$, where $P_k = \sum^{M}_{i=1} \bar p_{k, i}$. If the $\mathrm{SE}(\bar {p} _ {k})$ is above the tolerance, $M$ increases by 5 steps until the tolerance is reached.

Instead of drawing fresh hypotheses $\theta_k$ every time this arm's posterior changes, which would require new LLM queries, the existing pool of previously-drawn hypotheses is reused and reweighted by importance sampling. After drawing an initial $\theta_k$ from the posterior at the time, each time this arm is pulled again, its importance weight is calculated as the mismatch between the posterior it was originally drawn from and the current true posterior: $w_k \propto \text{Beta}(\theta_k;\alpha_n,\beta_n)/\text{Beta}(\theta_k;\alpha_{\text{int},k},\beta_{\text{int},k})$, normalized across all $K$ hypotheses currently held.

Apply the same decomposition to the weighted ensemble. With per-hypothesis LLM estimate $P_k$ and weights $w_k$, the epistemic uncertainty from an LLM is computed as, 

\begin{equation}
    U_{epi} = H\big[\sum_k w_k P_k\big] - \sum_k w_k, H(P_k)
\end{equation}

In practice, the tolerance for independent synthetic continuation and importance weighting saves roughly 548 times as many queries while providing strong performance in tracking epistemic uncertainty. A series of method verifications, including the accuracy and query cost, is performed. 

\subsection{Decodability analysis}
\label{method:decoding}
Epistemic uncertainty and other internal variables are decoded from the LLM's activation. At each trial, the LLM is instructed to output either "A" or "B" as its choice. A single forward pass is performed using TransformerLens \cite{Nanda2022}, and the residual stream at each layer is cached. A linear probe (Ridge regression, $\alpha$ = 10) is fit independently per layer. Decodability is reported as the coefficient of determination ($R^2$) pooled across all folds from a 5-fold cross-validation.  To properly examine whether the reported $R^2$ is genuine, it is compared with a shuffled baseline. Specifically, the decoding target is randomly shuffled 10 times per layer with different seeds, yielding the $R^2$ band for each layer. 

\subsection{Ablation and steering protocol}
\label{steering}
The ablation study reuses the coefficient vector obtained from the decoability analysis for the ablation and steering experiment. For layer selection, layers with positive $R^2$ that exceed the shuffled baseline are included. In the ablation, the protocol project out the component along the direction suggested by the coefficient vector from the internal activation. For the steering experiment, the protocol imposes an additive shift on the internal activation along the same direction. The strength of the steering is calibrated on the total variance of the internal activation in this layer. 

\subsection{Behavioral analysis}
\label{method:behavioral analysis}
Two behavioral metrics are derived to assess the LLM's behavior: regret and uncertainty preference. Following the convention in the RL literature, regret is computed as the difference between the reward probability of the chosen arm and that of the best arm, to evaluate the LLM's performance and exploration. In general, a high regret indicates a deviation from the current best arm, possibly due to insufficient adaptation or deliberate exploration. Furthermore, the uncertainty preference is computed as the ideal Bayesian observer's epistemic uncertainty of the chosen arm relative to the other. A positive (or negative) uncertainty preference suggests an uncertainty-approaching (or uncertainty-avoiding) tendency. 

\subsection{Cognitive modeling}
\label{method:modeling}
Several cognitive models have been developed and widely validated in psychology and neuroscience for use in the MAB task and to test potential exploration and its strategies. Four representative models are included here: a reinforcement learning-style baseline and its three variants with explicit exploration bonuses. The baseline model is the combination of the Rescorla-Wagner (RW) delta rule \cite{Rescorla1972} and the softmax choice function \cite{Hampton2006, daw2006}, a canonical model in the field of learning and decision-making \cite{doya2002, Behrens2007}. The learning and decision-making process in this task is then formalized as follows.

Similar in \ref{uncertainty decomposition method}, in the task, the agent (i.e., LLMs) chooses between two arms, $a \in \{0, 1\}$, receives probabilistic feedback, $R \in \{omission, reward\}$, and learns the prediction of the outcome of choosing a particular arm by learning the action value of the arm at trial $t$, $Q (t, a)$. $Q (0, a)$, the action value at the beginning of the episode, is initialized as 0.5. For the chosen arm, its action value is updated by the RW delta rule, 

\begin{equation}
    Q (t+1, a) = Q (t, a) + \alpha \delta_{t}
\end{equation}

where, 

\begin{equation}
    \delta_{t} = (R_{t} - Q (t, a))
\end{equation}

The $\delta_t$ is the reward prediction error (RPE) \cite{sutton1998}. $\alpha$ is a meta-parameter called the learning rate, controlling the proportion of RPE that is updated to the action value. There is no update for the action value of the unchosen arm.

The softmax choice function is simplified in the current two-armed case. At each trial, the probability of choosing arm 1 is computed as,

\begin{equation}
   P_1(t) = \sigma(\beta(Q(t,1) - Q (t, 0))) 
\end{equation}

where $\sigma(*)$ is the logistic function and $\beta$ is the inverse temperature, which generally captures the choice stochasticity that reflects random exploration \cite{doya2002, daw2006, gershman2018}. In general, a higher $\beta$ suggests a greedy reward-seeking behavior with less random exploration, while a low $\beta$ indicates a highly likely random exploration.

While preserving the same delta rule, three variants introduce the exploration bonus, $U(t, a)$, in the choice function, 

\begin{equation}
    P_1(t) = \sigma(\beta((Q(t,1) - Q (t, 0)) + \phi (U(t, 1) - U(t, 0))))
\end{equation}

The parameter $\phi$ controls the weight of the exploration bonus in the final choice, which captures the directed exploration tendency. While $U(0, a)$ is always initialized as 0, three variants differ in how to compute the $U(t, a)$. The first variant is adapted from the classical Upper Confidence Bound 1 algorithm (UCB1) \cite{auer2002}. The original algorithm was designed for stationary MAB, where the exploration bonus is determined by the total visit count of two arms. Since the task here is nonstationary, the temporal decaying count is adapted. In UCB1,

\begin{equation}
\label{UCB1}
    U(t+1,a) = \sqrt{\dfrac{2\ln(N(t+1, 0)+N(t+1, 1)+1)}{N(t, a)+\varepsilon}}, \quad \varepsilon = 0.1
\end{equation}

where $N(t, 0)$ and $N(t, 1)$ are the decaying visit count for two arms, computed as, 

\begin{equation}
    N(t+1,a) = 
\begin{cases}
    (1- \alpha) \times N(t,a) + 1, \text{a was chosen},\\
    N(t,a), \text{otherwise}.
\end{cases}
\end{equation}

In the second variant, the linear bonus model (LB), instead of using Eq.\ref{UCB1}, the $U(t, a)$ is computed directly (and linearly) from the $N(t, a)$, 

\begin{equation}
    U(t, a) = -N(t,a)
\end{equation}

The third variant computes $U(t, a)$ based on the epistemic uncertainty of an ideal Bayesian observer, $U_{epi, Baye}(t, a)$ (see \ref{uncertainty decomposition method}), which is called the epistemic uncertainty-driven model (EU).

All three variants are constructed so that a higher exploration bonus directly reflects higher epistemic uncertainty (i.e., in the EU model) or indirectly through the visit count (i.e., in the UCB1 and LB models). So that a high (or low) $\phi$ reflects more (or less) directed exploration and uncertainty approaching (avoiding). 

Following the convention in cognitive modeling, a model's fitting performance is evaluated using the cumulative Expected Log Predictive Density (ELPD) when predicting the actual LLM's choice, implemented in the stan package \cite{cmdstanr} via its Python interface. Each fit uses 4 MCMC chains with 1000 warm-up runs and 1000 sampling.

The best-fitting model is selected by K-fold cross-validation. Specifically, for each combination of conditions and each LLM, 20 episodes are divided into 10 folds. At each fold, the cognitive model is fit to the training fold and refit on the held-out fold to extract the ELPD. The winning model is then fit to the entire dataset to estimate the meta-parameter. We use 5-fold cross-validation to compare the models. All three variants with the directed exploration rule show a better fit to the LLMs' behavior than the baseline (baseline: $-1014.6400 \pm 137.3300$; UCB: $-738.0400 \pm 305.0900$; LB: $-713.0500 \pm 305.3800$; EU: $-759.7000 \pm 297.1700$; Expected Log Pointwise Predictive Density). The winning model, the LB model, is then the focus of the following meta-parameter analysis. The meta-parameters are estimated per condition combination. 

\section*{Acknowledgments}
This work was supported by the JST, Moonshot R\&D Grant Number JPMJMS2012. The authors declare no competing interests.

\section*{Code availability}

The code used to run the presented experiment and analysis are available at \hyperlink{https://github.com/JianningChen22/LLM_exploration_uncertainty.git}{https://github.com/JianningChen22/LLM\_exploration\_uncertainty.git}.
\bibliographystyle{unsrt}  
\bibliography{references}  

\newpage

\section*{Supplementary material}

\subsection*{Placement bias experiment}
\label{supply: placement}
\begin{figure}
  \centering
  \includegraphics[width = 0.75\textwidth]{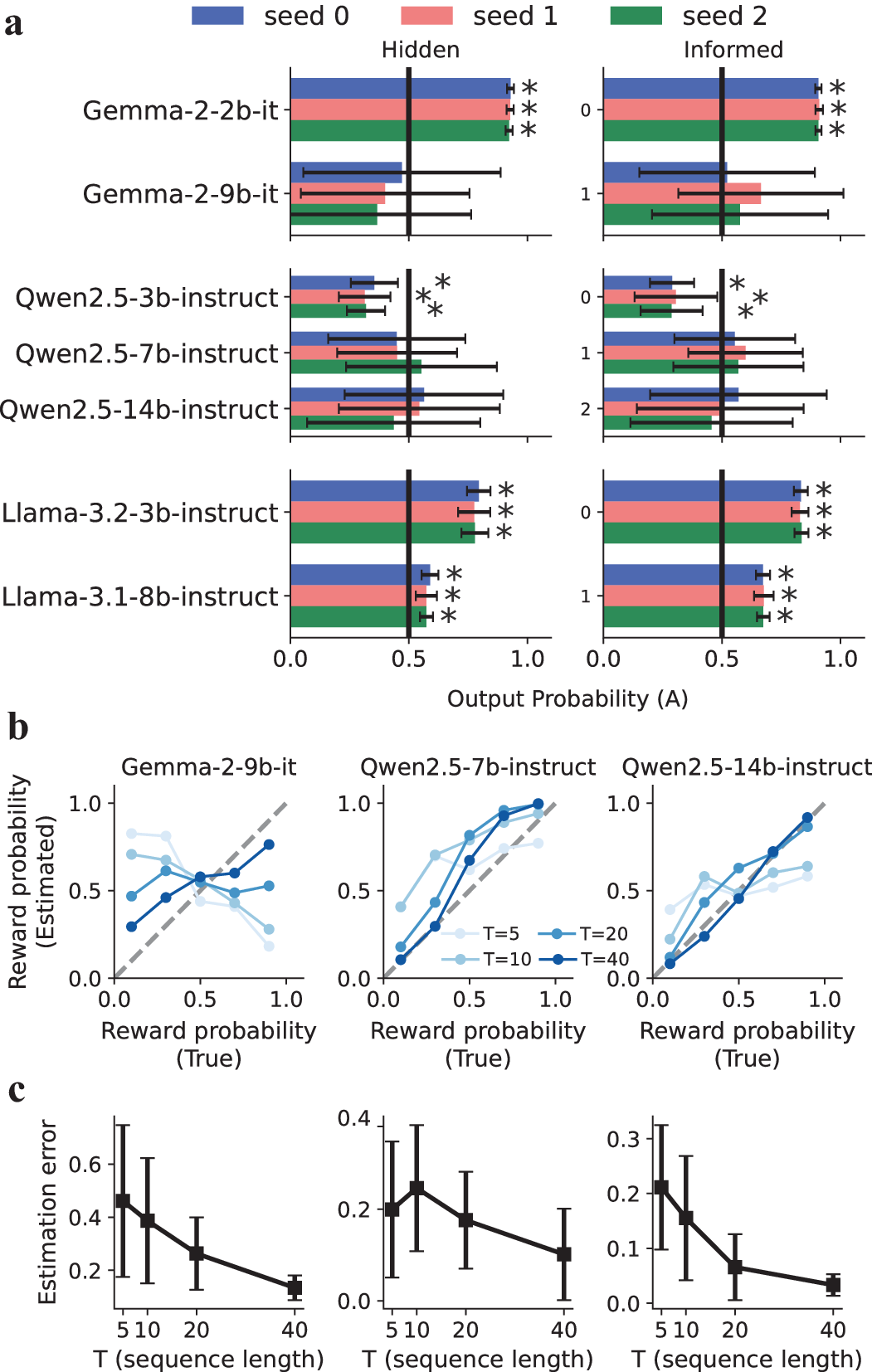}
  \caption{\textbf{Examination of placement and estimation bias in candidate LLMs.} \textbf{a}: The placement bias experiment. The output probability of choosing "A" when 7 LLMs were instructed to perform the 2-armed bandit with neutral reward settings in "hidden" (left) and "informed" (right) conditions, replicated across three random seeds (by colors). The vertical solid black line indicates the chance level. The star marks indicate the significance of whether the output probability is different from the chance level. \textbf{b \& c} The estimation bias experiment. With a different sequence length, $T$, (i.e., the number of available observations), the model's accuracy improves.}
  \label{S.1}
\end{figure}

In the presented study, we define the placement bias as a tendency to prefer an option because of its position in the prompt or in alphabetical order. To examine whether the LLMs exhibit such bias, we design an MAB experiment such that the reward setting is universally neutral (i.e., two arms share the same reward probabilities). If LLM has no such bias, the choice probability of A (i.e., the output probability) should be at the chance level (i.e., 50\%), since two arms do not differ in reward prediction. This experiment has 20 episodes. Within each episode, there are 2 blocks, 15 trials each, with different reward settings. As in the main experiment, the reward probability remains constant within each block. The same experiment was replicated with three different random seeds to ensure the robustness of the result.

Except for three models included in the main experiment, namely, Gemma-2-2b-it, Qwen2.5-7b-instruct, and Qwen2.5-14b-instruct, other models show choice probabilities significantly different from the chance level, regardless of the information condition. This experiment reveals that a considerable proportion of open-weight LLMs exhibit strong placement bias, pending further investigation. 

\subsection*{Estimation bias experiment}
\label{supply: estimation}
In this experiment, we investigate whether three models included in the main experiment exhibit estimation bias: misestimating the reward probability, which cannot be improved by learning. We design an observation task. In the task, we present the sequence of generated outcomes (e.g., "reward, omission, omission, reward,...") and ask for the model's estimate of the reward probability. To examine whether the estimate can be improved by learning, we vary the number of available observations.

The experiment shows that, although the capabilities for estimating the reward probability differ, accuracy improves as the number of observations increases. Although the result here ensures that no model exhibits concerning estimation bias, we note that Gemma-2-9b-it yields a notably unsatisfactory estimate when only a handful of observations are available.

\subsection*{Method verification: the uncertainty decomposition for LLM}
\label{supply:2}
We ran a series of tests to verify our proposed method of uncertainty decomposition for LLM. First, we examine whether the LLM's estimate of an independent synthetic continuation, $\bar p_{k, m}$, reaches its plateau level when 250 trials of a synthetic outcome are provided. We examine it by generating 15 independent synthetic continuations for each unique reward probability (i.e., 10\%, 30\%, 50\%, 70\%, and 90\%). We then query all three LLMs used in the main experiment for the $\bar p_{k, m}$ at different checkpoints (i.e., the first $N$ trials). For all three LLMs, the $\bar p_{k, m}$ reaches its plateau level past the 50-trial checkpoint and stays relatively stable, suggesting that providing 250 trials of synthetic continuation is enough to probe the plateau level of $\bar p_{k, m}$.

We then examine whether our proposed method tracks the true epistemic uncertainty well and how many queries the tolerance for independent synthetic continuation and importance weighting saves. We generate 4 episodes containing the signal-arm pulling history for 80 trials, for each reward probability (i.e., 10\%, 30\%, 50\%, 70\%, and 90\%). We test whether our method can track the true epistemic uncertainty of a Bayesian observer with known ground truth. Two versions of the methods are included: the full-K version, unmodified to save queries, and the adaptive-K version, which implements the tolerance and importance weighting steps. In general, two versions track the epistemic uncertainty of a Bayesian observer. Meanwhile, the adaptive-K version achieves performance comparable to full-K while using 548 times fewer queries, making this method feasible in practice.

Lastly, we examine whether the number of hypotheses affects the accuracy. In the same experiment as in the second verification, we vary the number of hypotheses from 5 to 80. We observe that the relative error shrinks monotonically as the number of hypotheses increases. However, the additional gain in accuracy plateaued as the number of hypotheses increased. 

\subsection*{Ablation study}
\label{supply:ablation}

\begin{figure}
    \centering
    \includegraphics[width=0.9\linewidth]{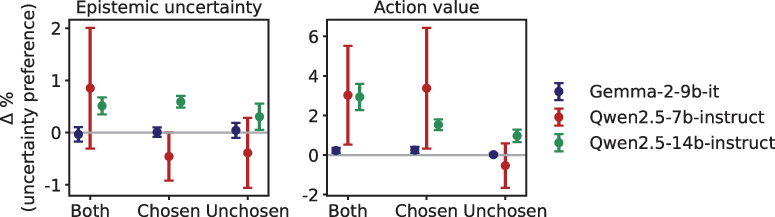}
    \caption{The ablation study. Six ablation experiments were conducted for epistemic uncertainty (left) and action value (right), with respect to both arms (both), the chosen arm only (chosen), and the unchosen arm only (unchosen). The change in uncertainty preference is estimated by multiplying the difference in logit probabilities between the two arms by their epistemic uncertainty. The change is reported as a percentage change divided by the uncertainty preference without ablation.}
    \label{fig:ablation_result}
\end{figure}

We performed an additional ablation study to determine whether ablating the component of internal activation associated with action value or epistemic uncertainty affects uncertainty preference. Ablation generally produces very limited effect on the final output. The strongest effect appears after ablating the action value for both arms for Qwen-7b ($3.0262\pm4.3212\%$) and Qwen-14b ($2.9338\pm1.1511\%$); meanwhile, ablating only the chosen arm preserves such effect (Qwen-7b: $3.3767\pm5.2918\%$; Qwen-14b:$1.5300\pm0.4632\%$) (Fig. \ref{fig:ablation_result}). The limited effect appears likely because the ablation protocol does not sufficiently remove the representation of these variables from the internal activation. After ablation, these variables can still be decoded from the internal activation without so much decrement in $R^2$. 

\end{document}